\pdfoutput=1
\documentclass[11pt,letterpaper]{article}
\usepackage[margin=1in]{geometry}
\usepackage[T1]{fontenc}
\usepackage{amsmath}
\usepackage{newtxtext,newtxmath}
\usepackage{authblk}
\usepackage{graphicx}
\usepackage[round]{natbib}
\usepackage{caption}
\usepackage{subcaption}
\usepackage{algorithm}
\usepackage[noend]{algorithmic}
\usepackage{booktabs}
\usepackage{xspace}
\usepackage{xcolor}
\usepackage[hyphens]{url}
\usepackage[colorlinks=true,linkcolor=blue!55!black,citecolor=blue!55!black,urlcolor=blue!55!black]{hyperref}
\hypersetup{
  pdftitle={A Principled Methodology for Motion Planning of Novel Robots: A Case Study on the Multi-Stable Robot},
  pdfauthor={Eyal Weiss, Yoav Harpaz, Lior Salem, Oren Salzman}
}
\newcommand{\Cpp}{C\raise.08ex\hbox{\tt ++}\xspace}

\title{A Principled Methodology for Motion Planning of Novel Robots:\\
A Case Study on the Multi-Stable Robot}

\author[1]{Eyal Weiss\thanks{Equal contribution.}}
\author[1]{Yoav Harpaz\protect\footnotemark[1]}
\author[2]{Lior Salem}
\author[1]{Oren Salzman\thanks{Corresponding author.}}
\affil[1]{Computer Science Department, Technion --- Israel Institute of Technology, Haifa, Israel}
\affil[2]{Autonomous Systems Program, Technion --- Israel Institute of Technology, Haifa, Israel}
\affil[ ]{\small\texttt{eyalw@andrew.cmu.edu, yoav.harpaz@campus.technion.ac.il,}}
\affil[ ]{\small\texttt{liorsal@campus.technion.ac.il, osalzman@cs.technion.ac.il}}
\date{}

\begin{document}

\maketitle

\begin{abstract}
The emergence of non-standard robotic platforms, such as the Multi-Stable Robot (MSR), presents a practical challenge: off-the-shelf motion planners are frequently inapplicable, yet the underlying computational bottlenecks often do not require entirely novel algorithmic paradigms. In this paper, we present a systematic methodology for constructing an effective motion-planning pipeline for the MSR, a growing soft robot characterized by a single internal pneumatic actuator, complex kinematics, and a discrete, high-dimensional configuration space. Rather than introducing new algorithmic primitives, our primary contribution is didactic. We outline a principled approach for researchers to transition from a naive baseline search to a highly optimized planner. By rigorously analyzing failure modes on concrete problem instances, we demonstrate how to map specific computational bottlenecks to appropriate, well-established techniques from the broader motion-planning literature. Specifically, we detail the sequential integration of an obstacle-aware visibility-graph heuristic, hierarchical subgoal decomposition, and multi-tier collision detection. Empirical results show that this targeted integration reduces node expansions by up to three orders of magnitude and successfully resolves previously intractable instances. By detailing the process of how this planner was engineered, this work serves as a practical guide for roboticists tackling novel hardware constraints, accompanied by a full open-source implementation to facilitate future research. Code and data are available at \url{https://github.com/eyal-weiss/MSR_public}.
\end{abstract}

\section{Introduction}
\label{sec:intro}

The field of robotics is increasingly moving beyond traditional rigid-body manipulators and wheeled mobile bases, driven by the need to operate in complex, unstructured environments~\citep{murphy2004human, Burgner-KahrsRC15}. This demand has spurred the development of diverse, non-standard robotic platforms featuring unconventional kinematics and actuation paradigms. Notable examples include highly articulated snake robots~\citep{LIU2021103785, Vaquero2024EELS}, continuously deformable continuum robots~\citep{Burgner-KahrsRC15, Yamauchi2022Continuum}, and growing (vine) robots that extend by everting material from their tip~\citep{hawkes2017soft, blumenschein2020design, Coad2020}. While these novel mechanical designs offer unparalleled physical adaptability, they frequently invalidate the underlying assumptions of standard motion-planning algorithms. Thus, off-the-shelf planners often fail or scale poorly when applied directly to the unique hardware constraints of these emerging systems.

One example of such a highly constrained, non-standard system is the \emph{multi-stable robot} (MSR)~\citep{ben2023growing}. The MSR is constructed from a serial chain of multistable, straw-like elements (conical frusta). Each element can transition between several stable discrete states (e.g., contracted, extended, or bent) under the pressure of a single pneumatic actuator that travels sequentially through the robot's interior. As each element passively maintains its geometry once reconfigured, the MSR requires no energy to hold a pose. Furthermore, the single-actuator design significantly reduces mechanical complexity compared to highly articulated robots that require one motor per joint. While recent multistable soft arms~\citep{shahryari2025programmable} and origami-based designs~\citep{bernardes2022origami} share the MSR's multistability principle, they rely on different actuation mechanisms, making the MSR's single-actuator sequential model unique.

However, the relative simplicity of the mechanical design shifts the burden of complexity directly to the computational domain, introducing severe challenges for motion planning. The configuration space of the MSR is both discrete and high-dimensional, even when considering planar (2D) movement as we do in this paper, scaling as $\mathcal{O}(N \cdot 4^N)$ for an $N$-link robot. The actuation model is highly constrained: the lone actuator can only modify one link at a time and must physically traverse the robot's body to reach the target link. Consequently, the robot's geometry undergoes complex, shape-dependent shifts with every actuation step. Related work on multilink planning~\citep{salzman2016motion} and continuum robot planning~\citep{rao2024towards, FuSSA23, gao2024study} tackles similar but kinematically distinct robots, while off-the-shelf state-of-the-art planners (e.g.,~\citealp{ThomasonKK24}), which typically assume continuous configuration spaces, independent joint actuation, and standard kinematic models, are rendered inapplicable. 

\textbf{Methodological Contribution.} Rather than introducing a novel, standalone planning algorithm, the primary contribution of this work is methodological and didactic. We present a systematic framework for constructing an efficient motion-planning pipeline tailored to the unique constraints of non-standard robots, utilizing the MSR as a driving case study. Specifically, we demonstrate how to iteratively assemble a highly effective planner from established algorithmic building blocks. While the techniques we employ (namely, visibility-graph heuristics~\citep{lozano1979algorithm}, hierarchical subgoal decomposition~\citep{lavalle2006planning}, and lazy collision detection~\citep{bohlin2000path}) are  rooted in classical motion-planning literature, the critical engineering process required to integrate them is rarely formalized. We explicitly detail this process: establishing a baseline, rigorously identifying and profiling specific algorithmic failure modes on concrete problem instances, and mapping each bottleneck to an appropriate, targeted algorithmic contribution. 

\textbf{Paper structure.}
The remainder of this paper details this iterative methodology. We first formalize the physical design and kinematic model of the MSR (Sec.~\ref{sec:robot}), followed by a  definition of the corresponding motion-planning problem, including the discrete configuration and action spaces (Sec.~\ref{sec:formulation}). We then introduce a baseline A*-based planner and analyze its computational bottlenecks on progressively harder instances (Sec.~\ref{sec:baseline}). To systematically resolve these failures, we introduce three targeted core interventions:
\begin{itemize}
    \item \textbf{Obstacle-Aware Heuristics (Sec.~\ref{sec:challenge1}):} We adapt a visibility-graph shortest-path formulation to guide the search, reducing node expansions by  up to~${\sim}640\times$.
    \item \textbf{Hierarchical Planning (Sec.~\ref{sec:challenge2}):} We introduce a subgoal decomposition strategy to mitigate the state-space explosion, enabling the resolution of multi-obstacle instances for robots with over 50 links.
    \item \textbf{Multi-Tier Collision Detection (Sec.~\ref{sec:challenge3}):} We integrate geometric optimizations that yield a $3$--$12\times$ throughput gain, scaling efficiently with robot length.
\end{itemize}
Finally, we provide a comprehensive empirical evaluation demonstrating the cumulative impact of our pipeline (Sec.~\ref{sec:experiments}). To facilitate further research on this platform and to serve as an educational resource, we provide an open-source implementation of the planner in \Cpp (for computational efficiency) and Python (GUI \& visualization), available at \url{https://github.com/eyal-weiss/MSR_public} (see Appendix~\ref{sup:code}). 
The \emph{problem$\to$diagnosis$\to$solution$\to$measurement} cycle we detail serves as a principled recipe for researchers addressing motion planning on emerging, highly-constrained hardware.

\section{The Multi-Stable Robot (MSR)}
\label{sec:robot}
To ground our framework, we first formalize the physical architecture and the  kinematic model of the MSR.

\subsection{Physical Architecture}
The MSR is a robotic system composed of a serial chain of $N$ multistable elements, realized physically as corrugated conical frusta which are  straw-like elements.\footnote{Here, we refer to the ``neck'' of the straw. Also referred to as the corrugated section, bellows, or the flexible joint.}
Leveraging the inherent multi-stability of these frusta~\citep{ilssar2022dynamics}, each discrete element can snap between distinct, mechanically stable morphological states in response to applied actuation.

\begin{figure}[t]
    \centering
    \begin{minipage}{0.62\linewidth}
    \centering
    \begin{subfigure}[t]{0.315\columnwidth}
        \centering
        \includegraphics[width=\linewidth]{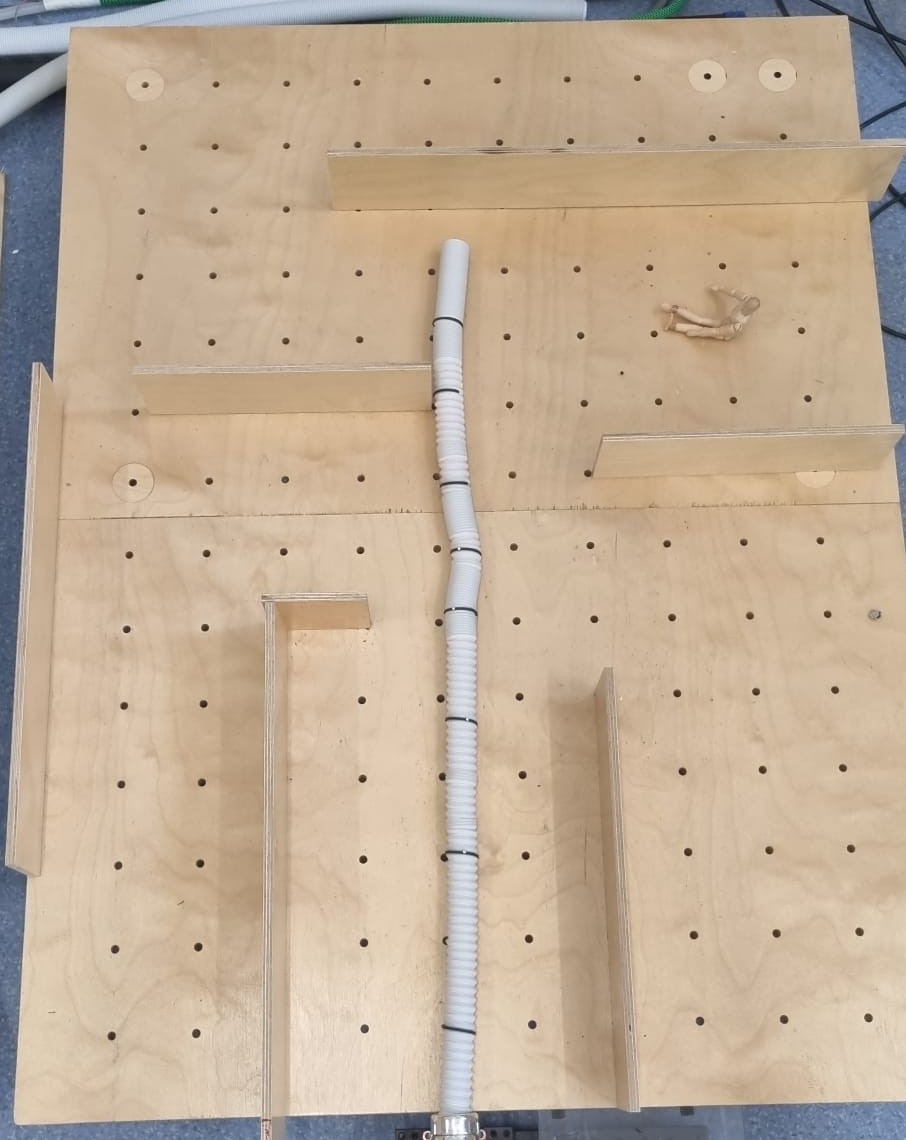}
        \caption{}
        \label{fig:robot_photo}
    \end{subfigure}
    \hfill
    \begin{subfigure}[t]{0.501\columnwidth}
        \centering
        \includegraphics[width=\linewidth]{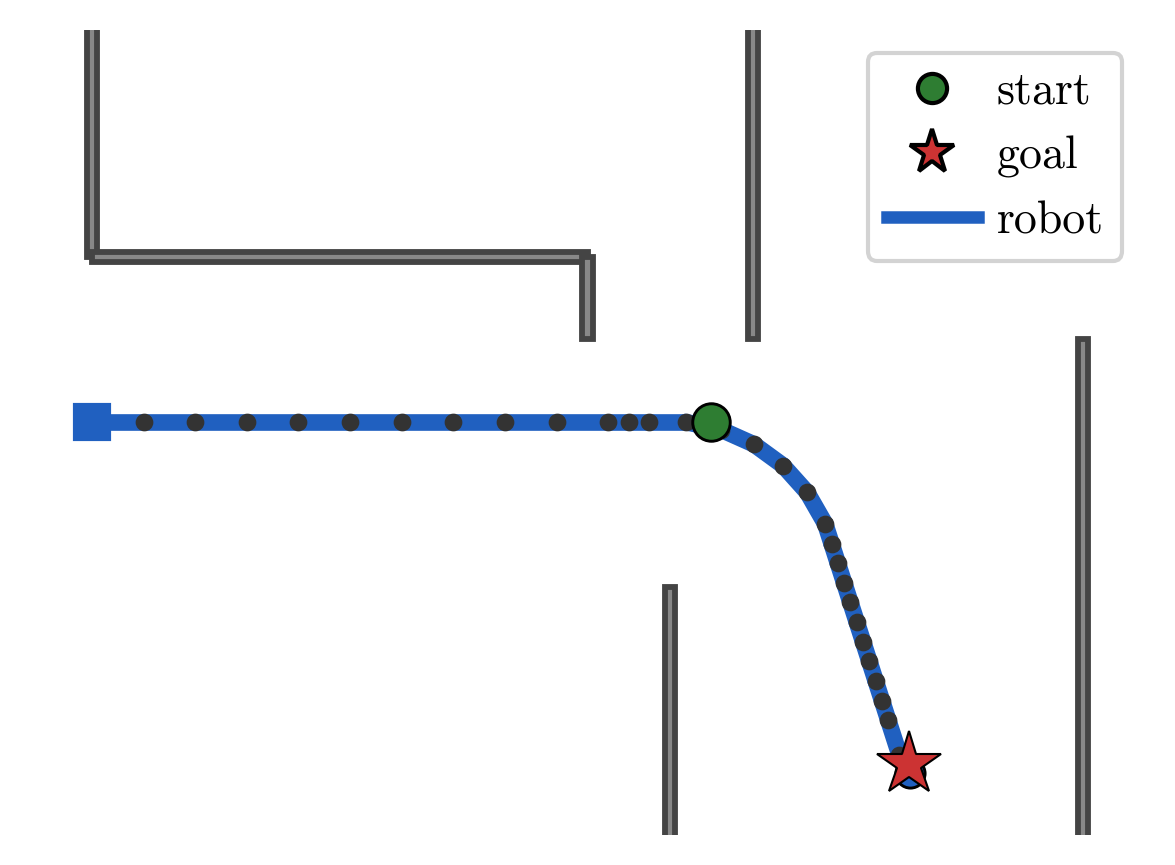}
        \caption{}
        \label{fig:robot_sim}
    \end{subfigure}
    \\[2mm]
    \begin{subfigure}[t]{0.807\columnwidth}
        \centering
        \includegraphics[width=\linewidth]{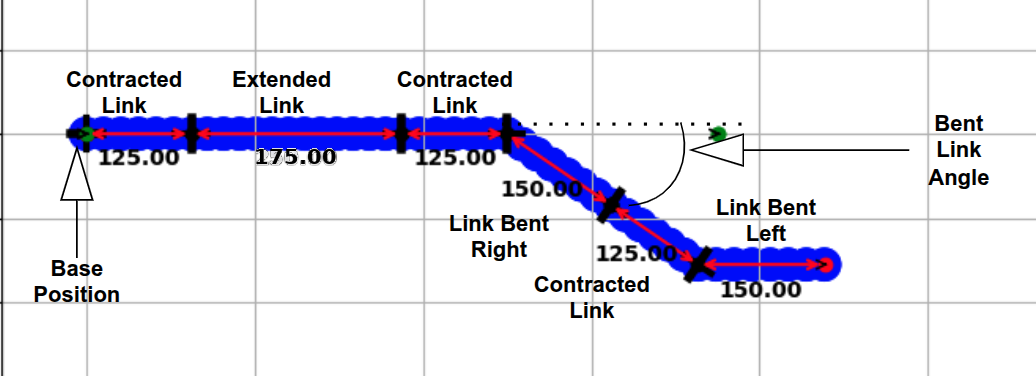}
        \caption{}
        \label{fig:robot_geom}
    \end{subfigure}
    \end{minipage}
    \caption{The multi-stable robot (MSR). (a)~Our physical prototype navigating obstacles on a pegboard, actuated by an internal pneumatic actuator. (b)~Our 2D kinematic simulator demonstrating the MSR navigating among polygonal obstacles. (c)~The discrete kinematic model: each link transitions between four stable states (contracted, extended, bent-right, bent-left) defining specific geometric footprints. The illustrated example utilizes $\ell_s = 150$, $\ell_d = 25$, and $\Theta \approx 20^\circ$. A 3D rendering of the robot is provided in Appendix~\ref{sup:rendering}.}
    \label{fig:robot}
\end{figure}

A defining characteristic of the MSR is its reliance on a solitary pneumatic actuator that traverses the robot's internal cavity. To induce a morphological transition at a given link, this internal actuator must physically navigate to the target link and apply localized force or torque. The resultant deformation, whether the frustum extends, contracts, or bends, is mechanically deterministic, governed by structural constraints inherent to the conical, straw-like geometry and material properties of the element. This single-actuator design guarantees that the robot requires zero continuous energy to maintain a given pose; however, it imposes a constraint on motion planning: state transitions must occur sequentially, and the actuation time is intrinsically coupled with the spatial location of the actuator.  Fig.~\ref{fig:robot} illustrates the physical prototype and its simulated counterpart. For mechanical specifications, we refer the reader to~\citet{ilssar2022dynamics}.

\subsection{Formal Kinematic Model}
\label{sec:kinematics}
From a computational perspective, we abstract the MSR as a discrete, planar kinematic chain comprising $N$ links. The local configuration of each link $i \in \{1, \dots, N\}$ is defined by a discrete state variable $s_{{\text{lnk},i}} \in \{C, E, B_R, B_L\}$, corresponding to the \emph{contracted}, \emph{extended}, \emph{bent-right}, and \emph{bent-left} states, respectively. 

Each state deterministically maps to a specific local geometry, parameterized by a length $\ell$ and an orientation change~$\Delta\theta$, as detailed in Table~\ref{tab:link_states}. 

\begin{table}[t]
\caption{Length and angle change for each discrete link state. Here, $\ell_s$ and $\ell_d$ denote the static and dynamic lengths of the frustum, respectively, and $\Theta$ represents the fixed bending angle.}
\label{tab:link_states}
\begin{center}
\begin{tabular}{lccc}
\toprule
\textbf{State} & \textbf{Length ($\ell$)} & \textbf{Angle Change ($\Delta\theta$)} \\
\midrule
Contracted ($C$) & $\ell_s - \ell_d$ & $0$ \\
Extended ($E$) & $\ell_s + \ell_d$ & $0$ \\
Bent-right ($B_R$) & $\ell_s$ & $-\Theta$ \\
Bent-left ($B_L$) & $\ell_s$ & $+\Theta$ \\
\bottomrule
\end{tabular}
\end{center}
\end{table}

The characteristic bending angle $\Theta$ is a fixed property of the frustum's physical dimensions, computed as $\Theta = \arccos\!\left(\frac{r_{\text{out}}^2 + r_{\text{in}}^2 - h_d^2}{2\, r_{\text{out}}\, r_{\text{in}}}\right)$, where $r_{\text{out}}$ and $r_{\text{in}}$ are the outer and inner radii, respectively, and $h_d = \sqrt{(r_{\text{out}} - r_{\text{in}})^2 + \ell_d^2}$ is the dynamic side-length~\citep{ilssar2022dynamics}.

Given the state vector for all $N$ links, the global pose of the robot is evaluated recursively via standard forward kinematics. Let $\mathbf{p}_i \in \mathbb{R}^2$ and $\theta_i \in [-\pi, \pi)$ denote the position and global orientation of the distal end of link $i$. The pose of the subsequent link is given by:
\begin{align}
    \mathbf{p}_{i+1} &= \mathbf{p}_i + \ell_i \begin{bmatrix} \cos\theta_i \\ \sin\theta_i \end{bmatrix}, &
    \theta_{i+1} &= \theta_i + \Delta\theta_i,
    \label{eq:fk}
\end{align}
where $\ell_i$ and $\Delta\theta_i$ are uniquely determined by $s_i$ (see Table~\ref{tab:link_states}). The spatial footprint of the entire robot is thus dictated by these discrete geometric transitions, terminating at the end-effector pose $(\mathbf{p}_N, \theta_N)$.

\section{Problem Formulation}
\label{sec:formulation}

Building upon the kinematic model established in Sec.~\ref{sec:kinematics}, we now formalize the configuration space, the discrete action space, and the specific motion-planning problem for the MSR.

\subsection{Configuration Space}
The complete configuration of the MSR, denoted as $q$, must capture both the morphological status of the robotic chain and the internal state of the pneumatic actuator. A configuration is uniquely defined by the tuple $q = (\mathbf{s}_{\text{lnk}}, p_{\text{acc}}, o_{\text{acc}})$, where:
\begin{enumerate}
    \item $\mathbf{s}_{\text{lnk}} = (s_{\text{lnk}, 1}, \ldots, s_{\text{lnk}, N}) \in \{C, E, B_R, B_L\}^N$ defines the discrete morphological status of all $N$ links.
    \item $p_{\text{acc}} \in \{1, \ldots, N\}$ represents the actuator position, denoting the index of the link currently hosting the internal actuator.
    \item $o_{\text{acc}} \in \{L, R\}$ indicates the binary orientation of the actuator, which dictates the direction (left or right) of a subsequent bending operation.
\end{enumerate}

The resulting discrete configuration space $\mathcal{Q}$ has a cardinality of $|\mathcal{Q}| = 4^N \cdot N \cdot 2$. To illustrate the computational scale, a modestly sized 30-link MSR yields a configuration space exceeding $7 \times 10^{19}$ valid configurations. While explicit enumeration of this space is intractable, its highly structured nature is amenable to the targeted heuristic-search techniques we develop in subsequent sections.

\subsection{Action Space}
Transitions between configurations are governed by a discrete set of primitive actions, denoted $\mathcal{U}$, which reflect the physical capabilities of the single internal actuator. From any given configuration $q$, the set of applicable actions includes:
\begin{itemize}
    \item \textbf{Morphological Actions:} \emph{Bend} ($B$), \emph{Extend} ($E$), and \emph{Contract} ($C$) transition the status of the currently occupied link, $s_{\text{lnk}, p_{\text{acc}}}$, to a bent (direction determined by~$o_{\text{acc}}$), extended, or contracted status, respectively.
    \item \textbf{Actuator Orientation:} \emph{Orient} ($O$) toggles the actuator's orientation $o_{\text{acc}}$ between $L$ and $R$.
    \item \textbf{Actuator Locomotion:} \emph{Move-forward} ($MF$) and \emph{Move-backward} ($MB$) incrementally translate the actuator position $p_{\text{acc}}$ by $+1$ or $-1$, strictly bounded by the interval $[1, N]$.
\end{itemize}

The maximum branching factor for any state is 6, which we trivially prune to 5 by prohibiting immediate inverse operations (e.g., executing $MF$ immediately followed by $MB$). Critically, this formulation explicitly captures the intrinsic \emph{actuator travel cost} of the MSR: inducing a morphological change at a distal link necessitates a sequence of intermediate $MF$ or $MB$ operations. This spatial-temporal coupling  diverges from standard multi-joint robotic models, necessitating specialized planning paradigms.

\subsection{The Motion-Planning Problem}
Let $\mathcal{Q}_{\text{free}} \subseteq \mathcal{Q}$ denote the obstacle-free configuration space, defined as the set of configurations where the geometric footprint of the robot (computed via Eq.~\ref{eq:fk}) does not intersect the polygonal obstacle set $\mathcal{O}$, and the base link remains rigidly fixed.

\textbf{Given:} A valid start configuration $q_{\text{start}} \in \mathcal{Q}_{\text{free}}$, a target end-effector pose $(\mathbf{p}_{\text{goal}}, \theta_{\text{goal}})$ with acceptable spatial and angular tolerances $(\epsilon_p, \epsilon_\theta)$, and a set of polygonal obstacles~$\mathcal{O}$.

\textbf{Find:} A sequence of actions $\pi = (u_1, u_2, \ldots, u_k)$, where $u_i \in \mathcal{U}$, that induces a trajectory of configurations $(q_0, q_1, \ldots, q_k)$ satisfying:
    (i)~$q_0 = q_{\text{start}}$,
    (ii)~the transition from $q_{i-1}$ to $q_i$ is the deterministic result of applying action~$u_i$,
    (iii)~the entire robot body strictly resides in the collision-free space at every step, i.e., $q_i \in \mathcal{Q}_{\text{free}}$ for all $i \in \{0, \dots, k\}$, and
    (iv)~the end-effector pose of the terminal configuration~$q_k$, denoted $(\mathbf{p}_N(q_k), \theta_N(q_k))$, satisfies the goal tolerances: $\|\mathbf{p}_N(q_k) - \mathbf{p}_{\text{goal}}\| \le \epsilon_p$ and $|\theta_N(q_k) - \theta_{\text{goal}}| \le \epsilon_\theta$.

\textbf{Objective:} Minimize the total number of applied actions, $|\pi| = k$, which effectively minimizes the time required to physically travel the internal actuator and sequence the morphological changes.

\section{A Baseline Motion Planner}
\label{sec:baseline}

Given the discrete configuration space $\mathcal{Q}$ and the combinatorial nature of the action space $\mathcal{U}$ formalized in Sec.~\ref{sec:formulation}, and specifically since the MSR's actuator-centric action model induces a constant small branching factor regardless of robot length, discrete heuristic search stands as a natural algorithmic approach. Alternative planning paradigms require unwieldy adaptations to fit the MSR's constraints: sampling-based planners~\citep{lavalle2006planning} are predominantly designed for continuous spaces; trajectory optimization methods struggle with the discrete, sequential nature of the individual actuator commands; and learning-based approaches typically require an existing expert planner to generate training data. Consequently, we begin our pipeline by constructing a baseline traditional search planner: A* search~\citep{hart1968formal} guided by a Euclidean distance heuristic and utilizing standard collision detection.

\subsection{Search Algorithm}
The baseline planner maintains an open list ordered by $f(q) = g(q) + h(q)$, where $g(q)$ represents the accumulated action cost (the discrete number of actions executed from~$q_{\text{start}}$), and $h(q)$ is a heuristic estimating the remaining cost to the goal. At each iteration, the planner expands the node with the minimum $f$-value, generates its valid successors via $\mathcal{U}$, and explicitly validates each against the obstacle set $\mathcal{O}$. For highly constrained instances, we transition to Weighted A* (wA*)~\citep{pohl1970heuristic}, ordering the search by $f(q) = g(q) + w \cdot h(q)$ for a weight $w > 1$. Typically, this allows planners to trade bounded sub-optimality for accelerated search times. 

\subsection{The Euclidean Heuristic and Admissibility}
To guide the search, the baseline heuristic estimates the minimum number of actions required to translate and rotate the end-effector to the goal:
\begin{equation}
    h_{\text{euc}}(q) = 2 \cdot \left( \left\lceil \frac{\|\mathbf{p}_{\text{goal}} - \mathbf{p}_N(q)\|}{\ell_E - \ell_C} \right\rceil + \left\lceil \frac{|\theta_{\text{goal}} - \theta_N(q)|}{\Theta} \right\rceil \right).
    \label{eq:h_euc}
\end{equation}
Here, $\mathbf{p}_N(q)$ and $\theta_N(q)$ denote the current end-effector position and orientation. The constants $\ell_E = \ell_s + \ell_d$ and $\ell_C = \ell_s - \ell_d$ represent the extended and contracted link lengths, respectively, while $\Theta$ is the discrete bending angle (see Table~\ref{tab:link_states}). The multiplicative factor of $2$ reflects the  two-step cost of any morphological change: the actuator must first travel to the target link ($MF$ or $MB$) and subsequently actuate it ($B$, $E$, or $C$). Evaluating $h_{\text{euc}}(q)$ takes $\mathcal{O}(1)$ time.

\textbf{A Note on Admissibility:} It is critical to note that $h_{\text{euc}}$ is \emph{not} formally admissible. While the equation bounds the local extension of a single link, the kinematic chain amplifies distal movements: bending a link near the robot's base rotates the entire downstream structure, potentially displacing the end-effector by a Euclidean distance far exceeding a single extension step. Because the tip displacement induced by a single action is highly dependent on the full kinematic state of the chain, designing an admissible yet informative heuristic for the MSR is highly challenging. Consequently, running A* (or wA*) with this heuristic does not guarantee formal bounds on solution optimality. Here, the weight $w$ serves  as an empirical parameter to balance computational expediency and solution quality.

\subsection{Baseline Collision Detection}
To validate configurations, each link is modeled by a polygonal footprint dictated by its frustum geometry. We approximate every link as a convex polygon (comprising~4 to 6 vertices, depending on its state) and test for geometric intersection against the  obstacle polygons $\mathcal{O}$ using the Separating Axis Theorem (SAT)~\citep{ericson2004realtime}. A configuration $q$ is deemed valid only if no link polygon overlaps with any obstacle. 

We  omit self-collision detection. Our physical prototype of the MSR possesses a cumulative bending limit beyond which the internal actuator cannot reliably travel; enforcing this structural limit within the planner naturally prevents the robotic chain from intersecting itself.

\subsection{Empirical Bottleneck Analysis}
\label{sec:baseline_fails}

On rudimentary instances, the baseline's computational performance is adequate: resolving a collision-free path for a 20-link robot typically requires expanding ${\sim}60$ nodes and completes in under 50\,ms. However, profiling the planner on progressively difficult instances reveals three  challenges where computational resources are exhausted (illustrated in Fig.~\ref{fig:challenges_overview}, Appendix~\ref{sup:failures}):

     \textbf{Heuristic Degradation in Cluttered Environments} (Sec.~\ref{sec:challenge1}): The Euclidean heuristic is  obstacle-agnostic. When an obstacle lies between the MSR and the goal, the heuristic becomes highly misleading, guiding the search into local minima. The planner aggressively exhausts memory exploring states where the end-effector is physically proximal to the goal but topologically trapped.
    
    \textbf{State-Space Explosion for High-DoF Chains} (Sec.~\ref{sec:challenge2}): The exponential dependence of the configuration space on the number of links ($|\mathcal{Q}| \propto 4^N$) implies that the search depth and branching factor may be too large to handle for long robots. For instances where $N \ge 50$ (generating a state space exceeding ${\sim}10^{32}$ discrete configurations), the baseline planner routinely times out or exceeds memory limits even in entirely obstacle-free environments.
    
     \textbf{Geometric Validation Overhead} (Sec.~\ref{sec:challenge3}): As both the robot length $N$ and the complexity of the obstacle set $|\mathcal{O}|$ increase, the number of naive SAT checks evaluated across all link--obstacle pairs increases dramatically. This renders standard collision detection the dominant bottleneck in the execution runtime.

The subsequent three sections systematically address these identified computational bottlenecks. Minor optimizations are not mentioned in the paper, for simplicity of the presentation, but are nevertheless included in our open-source planner implementation.

\section{Challenge 1: Heuristic Degradation}
\label{sec:challenge1}

\subsection{The Problem: Susceptibility to Local Minima}
\begin{figure}[t]
    \centering
    \includegraphics[width=0.55\linewidth]{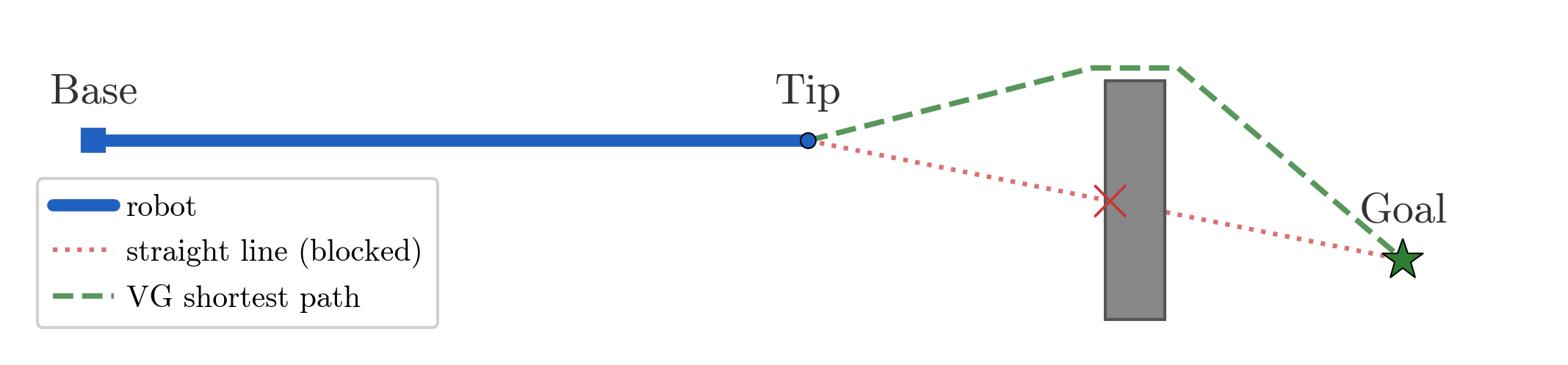}
    \caption{Heuristic degradation in the presence of a blocking wall (30-link MSR). The Euclidean heuristic (red dotted line) misleadingly guides the robot (blue) straight into the obstacle (gray). The obstacle-aware heuristic utilizes the visibility-graph shortest path (green dashed line) to route the search around the barrier, dramatically reducing node expansions.}
    \label{fig:challenge1}
\end{figure}

As established in Sec.~\ref{sec:baseline_fails}, the obstacle-agnostic Euclidean heuristic guides the search into local minima in cluttered environments. To quantify this bottleneck, consider a 30-link MSR tasked with circumventing a thin blocking wall (Fig.~\ref{fig:challenge1}). 
Using $h_{\text{euc}}$, the baseline planner (with $w=3$)
requires expanding 58,772 nodes and consumes 23 seconds, yielding a suboptimal trajectory of cost 49 (Table~\ref{tab:challenge1}).

\subsection{The Solution: Obstacle-Aware Heuristics}
To  resolve this bottleneck, the planner requires topological awareness. We achieve this by replacing the straight-line Euclidean distance with the shortest \emph{obstacle-free} path distance, estimated via a planar visibility graph~\citep{lozano1979algorithm, berg2008computational}. 

\textbf{Precomputation:} Before initiating the search, we construct a visibility graph $G_{\text{VG}} = (V, E)$. The vertex set~$V$ comprises the start position, the goal position, and the vertices of all polygonal obstacles in $\mathcal{O}$ (inflated by $r_{\text{out}}$, the maximum outer radius of the frustum, to ensure clearance). We then execute Dijkstra's algorithm~\citep{dijkstra1959note} from the goal vertex to compute the shortest obstacle-free path distance,~$d_{\text{VG}}(v, \mathbf{p}_{\text{goal}})$, for all $v \in V$.

\textbf{Online Evaluation:} During the search, evaluating the heuristic for a state $q$ requires connecting the current end-effector position $\mathbf{p}_N(q)$ to the precomputed graph. We define the topologically informed spatial distance as:
\begin{equation}
    D(\mathbf{p}_N(q)) = \min_{v \in \text{Vis}(\mathbf{p}_N(q))} \Big( \|\mathbf{p}_N(q) - v\| + d_{\text{VG}}(v, \mathbf{p}_{\text{goal}}) \Big),
\end{equation}
where $\text{Vis}(\mathbf{p})$ denotes the subset of vertices in $V$ visible from~$\mathbf{p}$. The obstacle-aware heuristic, $h_{\text{obs}}(q)$, is then formulated by substituting this distance into the original framework:
\begin{equation}
    h_{\text{obs}}(q) = 2 \cdot \left( \left\lceil \frac{D(\mathbf{p}_N(q))}{\ell_E - \ell_C} \right\rceil + \left\lceil \frac{|\theta_{\text{goal}} - \theta_N(q)|}{\Theta} \right\rceil \right).
    \label{eq:h_obs}
\end{equation}

\subsection{Empirical Impact}
While $h_{\text{obs}}$ remains theoretically inadmissible (due to the kinematic amplification discussed in Sec.~\ref{sec:baseline}), it provides guidance that effectively routes the search around barriers. 

Table~\ref{tab:challenge1} illustrates the profound impact of this heuristic. Substituting $h_{\text{euc}}$ with $h_{\text{obs}}$ collapses the search space, reducing node expansions by a factor of ${\sim}640\times$ and accelerating the runtime by a factor of ${\sim}380\times$, while simultaneously extracting a higher-quality solution. Crucially, in completely obstacle-free environments, $D(\mathbf{p}_N(q))$ reduces to the Euclidean distance, ensuring the heuristic incurs no unnecessary computational overhead if topological guidance is unneeded.

\begin{table}[t]
\caption{Node expansions, runtime, and solution cost for the Euclidean vs.\ obstacle-aware heuristic on the blocking wall scenario (30 links, $w{=}3$).}
\label{tab:challenge1}
\begin{center}
\begin{tabular}{lccc}
\toprule
\textbf{Heuristic} & \textbf{Nodes Expanded} & \textbf{Runtime} & \textbf{Cost} \\
\midrule
Euclidean & 58{,}772 & 23\,s & 49 \\
Obstacle-aware & \textbf{92} & \textbf{$<$1\,s} & \textbf{46} \\
\midrule
\emph{Improvement} & ${\sim}$640$\times$ & ${>}$380$\times$ & 6\% \\
\bottomrule
\end{tabular}
\end{center}
\end{table}

\section{Challenge 2: State-Space Explosion}
\label{sec:challenge2}

\subsection{The Problem: Intractability of High-DoF Chains}
As articulated in Sec.~\ref{sec:baseline_fails}, the exponential growth of the configuration space ($|\mathcal{Q}| \propto 4^N$) imposes a hard computational ceiling on search feasibility. For a highly articulated MSR (e.g., $N \ge 50$), the search depth required to traverse the environment scales linearly with $N$, while the combinatorial branching factor compounds at every step. Consequently, a monolithic or ``flat'' search architecture cannot be used. 

To demonstrate this limit, consider a 50-link MSR tasked with navigating through two narrow barrier obstacles (Fig.~\ref{fig:challenge2}). Even when augmented with the obstacle-aware heuristic (Sec.~\ref{sec:challenge1}) and the multi-tier collision detection introduced in the subsequent section (Sec.~\ref{sec:challenge3}), a flat Weighted A* search fails to find any solution. As shown in Table~\ref{tab:challenge2}, the flat search exhausts its memory or time budget after expanding between $3.9 \times 10^6$ and $9.0 \times 10^6$ nodes, without discovering a valid trajectory.

\subsection{The Solution: Hierarchical Subgoal Decomposition}
\label{sec:hierarchical}
We suggest to subdivide  the global planning problem into a sequence of locally tractable search episodes. Specifically, we introduce a two-tiered hierarchical planning framework, whose full pseudocode is provided in Alg.~\ref{alg:hierarchical} (Appendix~\ref{sup:alg}). This allows us to   dramatically reduce the effective search depth of any single planning phase.

\textbf{Level 1: Waypoint Generation.} We compute a  low-dimensional spatial path for the end-effector using a precomputed visibility graph $G_{\text{VG}}$. 
We introduce two optimizations to make these waypoints as effective as possible in practice:

\emph{Clearance Maximization:} As vertices of $G_{\text{VG}}$  graze obstacle corners, steering the robot's tip to these exact coordinates will likely induce collisions.
To avoid the computational overhead of explicitly constructing the medial axis of the free space, we employ a lightweight ray-casting procedure. From each waypoint, we cast radial rays to identify the nearest opposing obstacle boundaries, subsequently translating the waypoint to the geometric midpoint between these surfaces. This heuristically maximizes local clearance.
 
\emph{Laplacian Smoothing:} To prevent turns that exceed the MSR's curvature constraints, we distribute the turning effort evenly across the path. Each interior waypoint is iteratively updated via Laplacian smoothing: $$\mathbf{w}_i \leftarrow (1{-}\alpha)\mathbf{w}_i + \frac{\alpha}{2}(\mathbf{w}_{i-1} + \mathbf{w}_{i+1}).$$

The global goal is then appended to this refined sequence, yielding the final ordered set of subgoals $W:=(\mathbf{w}_1, \ldots, \mathbf{w}_{m+1})$.

\textbf{Level 2: Episodic Configuration Search.} We sequentially execute the A* planner (guided by $h_{\text{obs}}$) to route the system between consecutive waypoints. 
As intermediate subgoals specify only the target coordinates in $\mathbb{R}^2$, the orientation of the end effector is left unconstrained. 
In contrast, the final planning episode requires adherence to the global target pose $(\mathbf{p}_{\text{goal}}, \theta_{\text{goal}})$. 
The terminal configuration discovered in episode $i$ serves as~$q_{\text{start}}$ for episode $i+1$.

\subsection{Empirical Impact and Methodological Trade-offs}
\begin{figure}[t]
    \centering
    \includegraphics[width=0.50\linewidth]{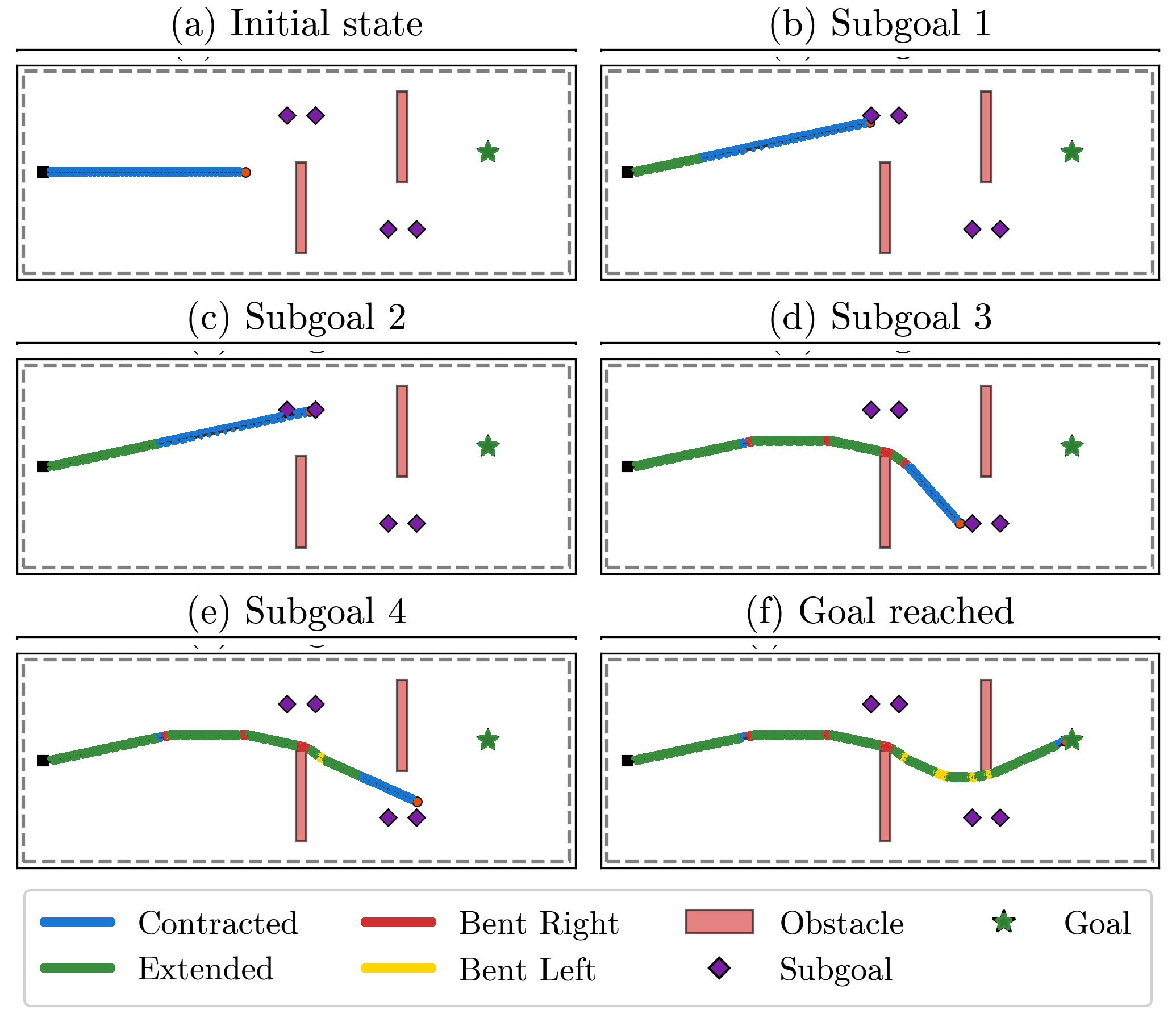}
    \caption{Hierarchical subgoal decomposition for a 50-link MSR navigating through barrier obstacles. Subgoals (diamond markers) are extracted from the visibility graph and translated to maximum-clearance points within the corridors. The planner sequentially routes the end-effector between these waypoints. Colors indicate link states (e.g., green and red correspond to E and $\text{B}_{\text{R}}$, respectively). The solution shown is illustrative: it comes from an earlier run of the planner than the runs reported in Table~\ref{tab:challenge2}, whose plans differ in detail.}
    \label{fig:challenge2}
\end{figure}

\begin{table}[t]
\caption{Search performance: Flat search vs.\ hierarchical decomposition (50 links, 2 barrier obstacles). Both configurations utilize the obstacle-aware heuristic and optimized collision detection. Flat search fails at every weight; its entry is the number of nodes expanded before it reached the memory limit or the 300-second timeout. Hierarchical entries are medians over 3 runs, and their node counts cover all search episodes, including those discarded by adaptive backtracking. These runs used a faster machine than the other experiments (Appendix~\ref{sup:params}), so their runtimes are not comparable with those of the other tables.}
\label{tab:challenge2}
\begin{center}
\begin{tabular}{lcccc}
\toprule
& \textbf{Flat Search} & \multicolumn{3}{c}{\textbf{Hierarchical Decomp.}} \\
\cmidrule(lr){2-2} \cmidrule(lr){3-5}
\textbf{Weight ($w$)} & \textbf{Nodes Exp.} & \textbf{Nodes Exp.} & \textbf{Runtime} & \textbf{Cost} \\
\midrule
1  & 3.9M (Memory)  & 58K   & 3.2\,s  & 95 \\
3  & 9.0M (Timeout) & 6.3K  & 0.27\,s & 113 \\
10 & 8.9M (Timeout) & 1.31M & 31.5\,s & 124 \\
\bottomrule
\end{tabular}
\end{center}
\end{table}
Table~\ref{tab:challenge2} demonstrates that hierarchical decomposition allows solving previously intractable problems efficiently. For the 50-link barrier scenario depicted in Fig.~\ref{fig:challenge2}, transitioning to the hierarchical framework with $w=3$ resolves the problem in 0.27 seconds, requiring 6.3K node expansions across all episodes. This is more than three orders of magnitude fewer than the $9.0 \times 10^6$ expansions after which the flat search was terminated. At $w=10$, the node count and the runtime are dominated by two attempts at the final episode that were cut off by the 15-second episode timeout, before adaptive backtracking (Appendix~\ref{sup:alg}) succeeded; the returned plan itself required only 2{,}073 expansions.

\textbf{Limitations:} This reduction in search complexity comes at the theoretical cost of global completeness and optimality. Committing the search to a specific, full-body configuration at an intermediate waypoint is a greedy decision. If the planner commits to a highly contorted morphology at $\mathbf{w}_i$, it may render the subsequent spatial waypoint $\mathbf{w}_{i+1}$ unreachable, despite the existence of a globally valid
(but structurally different) sequence. 

\section{Challenge 3: Geometric Validation Overhead}
\label{sec:challenge3}

\subsection{The Problem: The Scaling Cost of Intersection Tests}
As established in Sec.~\ref{sec:baseline_fails}, standard geometric validation  bottlenecks the baseline planner. Validating a single configuration requires $\mathcal{O}(N \cdot |\mathcal{O}|)$ Separating Axis Theorem (SAT) checks across all link--obstacle pairs. This consumes most of the runtime per generated node. Hence, even after using $h_{\text{obs}}$ and hierarchical subgoal decomposition which together dramatically reduce node count, planning runtime can still be demanding. Profiling reveals that most of the runtime (78\% on average) is spent on collision detection.

\subsection{The Solution: Multi-Tier Geometric Optimization}
\label{sec:multitier}
To alleviate this computational cost, we introduce a three-tiered collision-detection pipeline, illustrated schematically in Fig.~\ref{fig:collision_tiers} (Appendix~\ref{sup:collision}). Each tier is designed to   eliminate a specific class of redundant operations.

\textbf{Tier 1: Action-Space Culling (Geometry-Preserving Actions).} 
Actuator locomotion ($MF$, $MB$) and orientation~($O$) modify only the internal configuration variables ($p_{\text{acc}}$, $o_{\text{acc}}$). The global morphological status of the MSR remains  identical to the parent node's and, by definition, the node is  collision-free. Thus, no collision-detection is required  eliminating 25--48\% of SAT calls at no computational cost.

\textbf{Tier 2: Kinematic Prefix Culling.} When a morphological action ($B$, $E$, or $C$) is executed at actuator position $k$,  only the distal sub-chain (links $k$ through $N$) undergoes a geometric translation or rotation. The spatial footprint of the prefix sub-chain (links $1$ through $k-1$) remains  stationary. Thus, upon expansion, SAT checks are  restricted to the modified downstream links.

\textbf{Tier 3: Lazy Node Evaluation.} Standard A* wastes computational effort eagerly validating successors that are ultimately never expanded due to high $f$-values. We implement lazy evaluation~\citep{bohlin2000path}: successors are added to the open list assuming they are collision-free. Collision detection is  deferred until a node is extracted for expansion, at which point colliding nodes are discarded.

\subsection{Empirical Impact}
Because these three tiers address orthogonal sources of redundancy, their computational savings compound multiplicatively. Table~\ref{tab:challenge3} isolates the specific performance gains of the Tier~3 lazy evaluation module. For a 35-link MSR, deferred evaluation yields a baseline $2.0\times$ throughput speedup. As both the kinematic chain length and environmental clutter increase (e.g., $N=75$ with 3 obstacles), the volume of pruned checks rises proportionally, driving the isolated speedup to~$5.7\times$. Integrating this optimized geometric pipeline with the obstacle-aware heuristic (Sec.~\ref{sec:challenge1}) yields end-to-end runtime speedups exceeding $150\times$ on highly constrained problem instances.

\begin{table}[t]
\caption{Throughput improvement derived from lazy collision detection (Tier~3) across varying robot lengths and obstacle densities. Note: The obstacle-aware heuristic and Tiers 1--2 are active in all trials to isolate the specific impact of lazy evaluation.}
\label{tab:challenge3}
\begin{center}
\begin{tabular}{@{}lrccr@{}}
\toprule
\textbf{Scenario} & \textbf{Nodes} & \textbf{W.o. lazy} & \textbf{With lazy} & \textbf{Speedup} \\
\midrule
$N=35$, 1 obs ($w{=}3$)  & 197    & 0.12\,s  & \textbf{0.06\,s}  & 2.0$\times$ \\
$N=50$, 2 obs ($w{=}3$)  & 73\,K  & 53.9\,s  & \textbf{15.9\,s}  & 3.4$\times$ \\
$N=75$, 3 obs ($w{=}10$) & 23\,K  & 30.3\,s  & \textbf{5.3\,s}   & 5.7$\times$ \\
\bottomrule
\end{tabular}
\end{center}
\end{table}

\section{Empirical Evaluation}
\label{sec:experiments}

To validate our framework, we evaluate the integrated pipeline across a benchmark suite of 44 specialized scenarios (5 to 100 links and up to 73 obstacles; the scenarios reported below have $N \in \{20, \dots, 75\}$ and up to 12 obstacles). We compare the \emph{Baseline Planner} (A* using $h_{\text{euc}}$ and eager validation) against the \emph{Full Planner} (Lazy A* using $h_{\text{obs}}$, multi-tier validation, and hierarchical decomposition). The Baseline Planner is our implementation as it stood before the interventions of Secs.~\ref{sec:challenge1}--\ref{sec:challenge3}. It is not the Euclidean starting point of Tables~\ref{tab:challenge1} and~\ref{tab:ablation}, which runs on the current implementation with collision-detection Tiers~1--2 enabled. The two differ in node counts on most scenarios (e.g., 47\,K vs.\ 59\,K on the wall scenario), so part of the gain in Table~\ref{tab:experiments} reflects implementation changes made alongside the three interventions. Runs were executed on an Intel Core i7 (16\,GB RAM) with a 300-second timeout. Full configurations and scenario files are open-sourced.

\subsection{End-to-End Performance}
Table~\ref{tab:experiments} highlights the pipeline's  impact. On the 30-link wall scenario, topological guidance ($h_{\text{obs}}$) resolves  local minima, reducing node expansions by ${\sim}62\times$ and accelerating search by $174\times$. Furthermore, while the baseline entirely fails on highly articulated chains ($N=75$), the integrated pipeline maintains tractability. Counter-intuitively, constrained environments (e.g., 75-link, 3 obs) often resolve much faster than obstacle-free spaces; physical barriers restrict the valid configuration space, effectively funneling permissible morphologies and naturally pruning the branching factor.

\begin{table}[t]
\caption{End-to-end comparison between  baseline planner and full planner on a representative subset of 44 tested scenarios. Medians over 3 runs. For the Full Planner, node counts are summed over all search episodes. Additional scenarios are reported in Table~\ref{tab:experiments_full} (Appendix~\ref{sup:fulltable}).}
\label{tab:experiments}
\begin{center}
\begin{tabular}{@{}ll rr rr r@{}}
\toprule
& & \multicolumn{2}{c}{\textbf{Baseline}} & \multicolumn{2}{c}{\textbf{Full}} & \\
\cmidrule(lr){3-4} \cmidrule(lr){5-6}
\textbf{Scenario} & $w$ & \textbf{Nodes} & \textbf{Time} & \textbf{Nodes} & \textbf{Time} & \textbf{Speedup} \\
\midrule
$N=20$, 0 obs    & 1  & 59      & $<$1\,s  & 60      & $<$1\,s          & 1.0$\times$ \\
$N=35$, 1 obs    & 3  & 5{,}864 & 6.5\,s   & \textbf{29}  & $<$\textbf{1\,s} & 157$\times$ \\
$N=50$, 0 obs    & 3  & 450\,K  & 132\,s   & \textbf{146\,K} & \textbf{16\,s}   & 8.3$\times$ \\
$N=50$, 2 obs    & 3  & TO      & TO       & \textbf{73\,K}  & \textbf{16\,s} & $\infty$ \\
$N=30$, wall     & 3  & 47\,K   & 44\,s    & \textbf{762}    & $<$\textbf{1\,s} & 174$\times$ \\
$N=75$, 3 obs    & 10 & 57\,K   & 146\,s   & \textbf{23\,K}   & \textbf{5.2\,s}  & 28$\times$ \\
\bottomrule
\end{tabular}
\end{center}
\end{table}

\subsection{Ablation Analysis}
Table~\ref{tab:ablation} isolates the interdependencies of our optimizations via a progressive feature addition study. The results  demonstrate that for high-DoF chains, isolated enhancements are insufficient. Topological guidance prevents local minima but succumbs to state-space explosion; adding multi-tier collision culling accelerates per-node processing but still times out. Only the fully synthesized architecture, combining heuristic guidance, throughput optimization, and hierarchical depth reduction, successfully yields a valid trajectory.

\textbf{Robustness and baselines.} To verify that our evaluation does not overfit hand-crafted topologies, we tested the pipeline on 45 procedurally generated environments with randomized obstacle layouts and goals, solving 87\%, 73\%, and 47\% of the 20-, 40-, and 60-link instances, respectively; failures concentrate where goal poses sit tightly against obstacle boundaries. An adapted RRT baseline solved only trivial obstacle-free instances, and synthesized trajectories were validated on a physical 50-link prototype (Fig.~\ref{fig:robot_photo}). Appendices~\ref{sup:validations} and~\ref{sup:hardware} report the randomized-environment breakdown, the RRT comparison, and the hardware validation in full.

\begin{table}[t]
\caption{Ablation: progressive feature addition.}
\label{tab:ablation}
\begin{center}
\begin{tabular}{@{}ll rrrr@{}}
\toprule
& & \multicolumn{4}{c}{\textbf{Runtime}} \\
\cmidrule(lr){3-6}
\textbf{Scenario} & $w$ & \textbf{Eucl.} & \textbf{+OA} & \textbf{+Lazy} & \textbf{+Sub.} \\
\midrule
$N=30$, wall   & 3  & 23\,s   & 0.06\,s & 0.05\,s          & \textbf{0.25\,s} \\
$N=30$, wall   & 1  & TO      & TO      & TO               & \textbf{0.3\,s} \\
$N=35$, 1 obs  & 3  & 2.9\,s  & 0.12\,s & 0.06\,s          & \textbf{0.04\,s} \\
$N=50$, 2 obs  & 3  & 54\,s   & 54\,s   & \textbf{16\,s}   & 16\,s \\
$N=75$, 3 obs  & 10 & 31\,s   & 30\,s   & 5.3\,s  & \textbf{5.2\,s} \\
$N=75$, 8 obs  & 10 & 257\,s  & 256\,s  & 42\,s   & \textbf{41\,s} \\
\bottomrule
\end{tabular}
\end{center}
\end{table}

\section{Future Work}
\label{sec:conclusion}

The most immediate extension is generalizing the architecture to three dimensions. Hierarchical decomposition and structural collision-culling (Tiers~1--2) carry over directly, whereas geometric validation (Tier~3) requires 3D convex distance algorithms such as GJK~\citep{ericson2004realtime}. The obstacle-aware heuristic is the harder problem: exact 3D visibility graphs are intractable, so topological guidance would need a sampling-based approximation (PRM or voxelized Dijkstra). Furthermore, bridging the sim-to-real gap further demands non-linear dynamic models and closed-loop execution control to counter morphological drift under gravitational and frictional loads.

\section*{Acknowledgments}
This work was supported by the Israel Ministry of Energy. This research was supported in part by the Technion Autonomous Systems Program (TASP). The MSR hardware was developed by Ben Abu, Veksler, Elbaz, Zigelman, and Gat at the Faculty of Mechanical Engineering, Technion.
AI-based tools were used to assist in writing and editing portions of this manuscript.

\bibliographystyle{plainnat}
\bibliography{references}

\begin{thebibliography}{25}
\providecommand{\natexlab}[1]{#1}
\providecommand{\url}[1]{\texttt{#1}}
\expandafter\ifx\csname urlstyle\endcsname\relax
  \providecommand{\doi}[1]{doi: #1}\else
  \providecommand{\doi}{doi: \begingroup \urlstyle{rm}\Url}\fi

\bibitem[Ben~Abu et~al.(2023)Ben~Abu, Veksler, Elbaz, Zigelman, and
  Gat]{ben2023growing}
Ezra Ben~Abu, Yaron Veksler, Shai Elbaz, Anna Zigelman, and Amir~D Gat.
\newblock Growing structure based on viscous actuation of constrained
  multistable elements.
\newblock \emph{Advanced Materials Technologies}, 8\penalty0 (14):\penalty0
  2202184, 2023.

\bibitem[Bernardes and Viollet(2022)]{bernardes2022origami}
Evandro Bernardes and St{\'e}phane Viollet.
\newblock Design of an origami bendy straw for robotic multistable structures.
\newblock \emph{Journal of Mechanical Design}, 144\penalty0 (3):\penalty0
  033301, 2022.

\bibitem[Blumenschein et~al.(2020)Blumenschein, Coad, Haggerty, Okamura, and
  Hawkes]{blumenschein2020design}
Laura~H Blumenschein, Margaret~M Coad, David~A Haggerty, Allison~M Okamura, and
  Elliot~W Hawkes.
\newblock Design, modeling, control, and application of everting vine robots.
\newblock \emph{Frontiers in Robotics and AI}, 7:\penalty0 548266, 2020.

\bibitem[Bohlin and Kavraki(2000)]{bohlin2000path}
Robert Bohlin and Lydia~E Kavraki.
\newblock Path planning using lazy {PRM}.
\newblock In \emph{Proc. IEEE Int. Conf. Robotics and Automation (ICRA)}, pages
  521--528, 2000.

\bibitem[Burgner-Kahrs et~al.(2015)Burgner-Kahrs, Rucker, and
  Choset]{Burgner-KahrsRC15}
Jessica Burgner-Kahrs, D.~Caleb Rucker, and Howie Choset.
\newblock Continuum robots for medical applications: {A} survey.
\newblock \emph{{IEEE} Trans. Robotics}, 31\penalty0 (6):\penalty0 1261--1280,
  2015.

\bibitem[Coad et~al.(2020)Coad, Blumenschein, Cutler, et~al.]{Coad2020}
Margaret~M. Coad, Laura~H. Blumenschein, Sadie Cutler, et~al.
\newblock Vine robots.
\newblock \emph{IEEE Robotics \& Automation Magazine}, 27\penalty0
  (3):\penalty0 120--132, 2020.

\bibitem[de~Berg et~al.(2008)de~Berg, Cheong, van Kreveld, and
  Overmars]{berg2008computational}
Mark de~Berg, Otfried Cheong, Marc van Kreveld, and Mark Overmars.
\newblock \emph{Computational Geometry: Algorithms and Applications}.
\newblock Springer, 3rd edition, 2008.

\bibitem[Dijkstra(1959)]{dijkstra1959note}
Edsger~W Dijkstra.
\newblock A note on two problems in connexion with graphs.
\newblock \emph{Numerische Mathematik}, 1\penalty0 (1):\penalty0 269--271,
  1959.

\bibitem[Ericson(2004)]{ericson2004realtime}
Christer Ericson.
\newblock \emph{Real-Time Collision Detection}.
\newblock CRC Press, 2004.

\bibitem[Fu et~al.(2023)Fu, Solovey, Salzman, and Alterovitz]{FuSSA23}
Mengyu Fu, Kiril Solovey, Oren Salzman, and Ron Alterovitz.
\newblock Toward certifiable optimal motion planning for medical steerable
  needles.
\newblock \emph{Int. J. Robotics Res.}, 42\penalty0 (10):\penalty0 798--826,
  2023.

\bibitem[Gao et~al.(2024)Gao, Li, Liu, Ge, and Song]{gao2024study}
Guohua Gao, Dongjian Li, Kai Liu, Yuxin Ge, and Chunxu Song.
\newblock A study on path-planning algorithm for a multi-section continuum
  robot in confined multi-obstacle environments.
\newblock \emph{Robotica}, 42\penalty0 (10):\penalty0 3324--3347, 2024.

\bibitem[Hart et~al.(1968)Hart, Nilsson, and Raphael]{hart1968formal}
Peter~E Hart, Nils~J Nilsson, and Bertram Raphael.
\newblock A formal basis for the heuristic determination of minimum cost paths.
\newblock \emph{IEEE Transactions on Systems Science and Cybernetics},
  4\penalty0 (2):\penalty0 100--107, 1968.

\bibitem[Hawkes et~al.(2017)Hawkes, Blumenschein, Greer, and
  Okamura]{hawkes2017soft}
Elliot~W Hawkes, Laura~H Blumenschein, Joseph~D Greer, and Allison~M Okamura.
\newblock A soft robot that navigates its environment through growth.
\newblock \emph{Science Robotics}, 2\penalty0 (8):\penalty0 eaan3028, 2017.

\bibitem[Ilssar et~al.(2022)Ilssar, Pukshansky, Or, and
  Gat]{ilssar2022dynamics}
Dotan Ilssar, Michael Pukshansky, Yizhar Or, and Amir~D Gat.
\newblock Dynamics of reconfigurable strawlike elements.
\newblock \emph{Physical Review Applied}, 18\penalty0 (3):\penalty0 034041,
  2022.

\bibitem[LaValle(2006)]{lavalle2006planning}
Steven~M LaValle.
\newblock \emph{Planning Algorithms}.
\newblock Cambridge University Press, 2006.

\bibitem[Liu et~al.(2021)Liu, Tong, and Liu]{LIU2021103785}
Jindong Liu, Yuchuang Tong, and Jinguo Liu.
\newblock Review of snake robots in constrained environments.
\newblock \emph{Robotics and Autonomous Systems}, 141:\penalty0 103785, 2021.

\bibitem[Lozano-P{\'e}rez and Wesley(1979)]{lozano1979algorithm}
Tom{\'a}s Lozano-P{\'e}rez and Michael~A Wesley.
\newblock An algorithm for planning collision-free paths among polyhedral
  obstacles.
\newblock \emph{Communications of the ACM}, 22\penalty0 (10):\penalty0
  560--570, 1979.

\bibitem[Murphy(2004)]{murphy2004human}
Robin~R Murphy.
\newblock Human-robot interaction in rescue robotics.
\newblock \emph{IEEE Systems, Man, and Cybernetics Part C}, 34\penalty0
  (2):\penalty0 138--153, 2004.

\bibitem[Pohl(1970)]{pohl1970heuristic}
Ira Pohl.
\newblock Heuristic search viewed as path finding in a graph.
\newblock \emph{Artificial Intelligence}, 1\penalty0 (3-4):\penalty0 193--204,
  1970.

\bibitem[Rao et~al.(2024)Rao, Salzman, and Burgner-Kahrs]{rao2024towards}
Priyanka Rao, Oren Salzman, and Jessica Burgner-Kahrs.
\newblock Towards contact-aided motion planning for tendon-driven continuum
  robots.
\newblock \emph{{IEEE} Robotics Autom. Lett.}, 9\penalty0 (5):\penalty0
  4687--4694, 2024.

\bibitem[Salzman et~al.(2016)Salzman, Solovey, and Halperin]{salzman2016motion}
Oren Salzman, Kiril Solovey, and Dan Halperin.
\newblock Motion planning for multilink robots by implicit configuration-space
  tiling.
\newblock \emph{IEEE Robotics and Automation Letters}, 1\penalty0 (2):\penalty0
  760--767, 2016.

\bibitem[Shahryari et~al.(2025)]{shahryari2025programmable}
Benyamin Shahryari et~al.
\newblock Programmable shape-preserving soft robotics arm via multimodal
  multistability.
\newblock \emph{Advanced Functional Materials}, 35\penalty0 (6):\penalty0
  2407651, 2025.

\bibitem[Thomason et~al.(2024)Thomason, Kingston, and Kavraki]{ThomasonKK24}
Wil Thomason, Zachary Kingston, and Lydia~E. Kavraki.
\newblock Motions in microseconds via vectorized sampling-based planning.
\newblock In \emph{{IEEE} International Conference on Robotics and Automation
  ({ICRA})}, pages 8749--8756, 2024.

\bibitem[Vaquero et~al.(2024)Vaquero, Daddi, Thakker, et~al.]{Vaquero2024EELS}
T.~S. Vaquero, G.~Daddi, R.~Thakker, et~al.
\newblock {EELS}: Autonomous snake-like robot with task and motion planning
  capabilities for ice world exploration.
\newblock \emph{Science Robotics}, 9\penalty0 (88):\penalty0 eadh8332, 2024.

\bibitem[Yamauchi et~al.(2022)Yamauchi, Ambe, Nagano,
  et~al.]{Yamauchi2022Continuum}
Yu~Yamauchi, Yuichi Ambe, Hikaru Nagano, et~al.
\newblock Development of a continuum robot enhanced with distributed sensors
  for search and rescue.
\newblock \emph{ROBOMECH Journal}, 9:\penalty0 8, 2022.

\end{thebibliography}

\clearpage
\appendix
\section*{Appendix}
\noindent
The appendices contain supporting material.
Appendix~\ref{sup:rendering} shows a 3D rendering of the robot
(Sec.~\ref{sec:robot}). Appendix~\ref{sup:failures}
illustrates the three computational bottlenecks of the baseline planner
(Sec.~\ref{sec:baseline_fails}). Appendix~\ref{sup:alg} gives the full pseudocode of the
hierarchical subgoal decomposition together with the adaptive-backtracking mechanism
(Sec.~\ref{sec:challenge2}). Appendix~\ref{sup:collision} illustrates the multi-tier
collision-detection pipeline (Sec.~\ref{sec:challenge3}). Appendix~\ref{sup:fulltable}
gives additional end-to-end results beyond the subset reported in the main text. Appendix~\ref{sup:validations} reports the randomized-environment
study and the RRT comparison in full, and Appendix~\ref{sup:hardware} the hardware
validation and the kinematic limitations it exposed (all Sec.~\ref{sec:experiments}).
Appendix~\ref{sup:params} states the experimental protocol, all parameter values, the
seeding scheme and the computing infrastructure. Appendix~\ref{sup:code} describes the
open-source implementation, and Appendix~\ref{sup:futurework} expands the future-work
discussion.

\section{3D Rendering of the MSR}
\label{sup:rendering}

\begin{figure}[ht]
    \centering
    \includegraphics[width=0.55\linewidth]{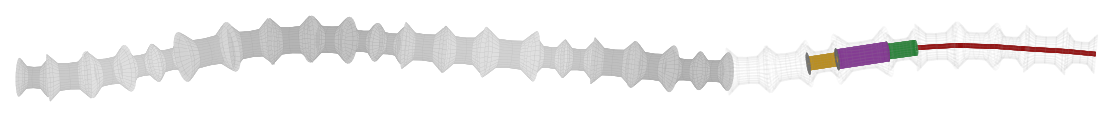}
    \caption{3D rendering of the MSR highlighting the serial chain of conical frusta and the internal actuator (colored) positioned within the tubular cavity.}
    \label{fig:robot_3d}
\end{figure}

Fig.~\ref{fig:robot_3d} complements the physical prototype and kinematic model shown in
Fig.~\ref{fig:robot}.

\section{Failure Modes of the Baseline Planner}
\label{sup:failures}

\begin{figure}[ht]
    \centering
    \includegraphics[width=0.75\linewidth]{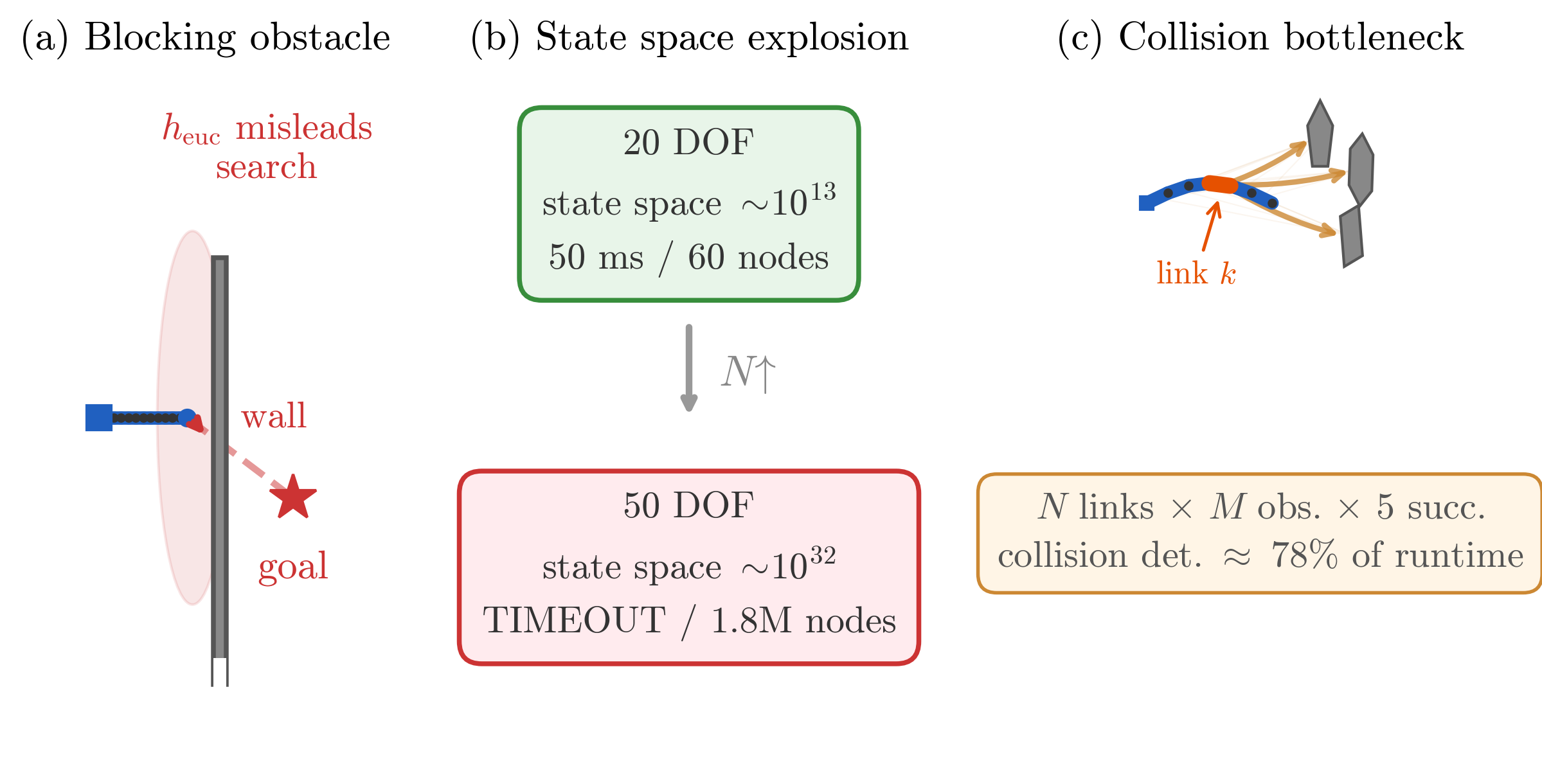}
    \caption{Visual summary of the computational bottlenecks of the baseline planner: (a)~heuristic degradation trapped in local minima, (b)~state-space explosion for highly articulated chains, and (c)~the scaling overhead of geometric validation.}
    \label{fig:challenges_overview}
\end{figure}

The baseline A* planner, guided by the Euclidean heuristic $h_{\text{euc}}$ and using
eager collision validation, exhausts its computational resources in three distinct ways
as problem instances become harder. Fig.~\ref{fig:challenges_overview} summarizes these
bottlenecks; each is diagnosed and addressed in a dedicated section (Secs.~\ref{sec:challenge1}--\ref{sec:challenge3}).

\section{Hierarchical Subgoal Decomposition}
\label{sup:alg}

\subsection{Pseudocode}

Alg.~\ref{alg:hierarchical} states the two-tiered hierarchical planning framework
described in Sec.~\ref{sec:hierarchical}. Level~1 generates a low-dimensional sequence of
spatial waypoints from the visibility graph $G_{\text{VG}}$, applying clearance
maximization and Laplacian smoothing. Level~2 then runs the A* planner (guided by
$h_{\text{obs}}$) episodically between consecutive waypoints, requiring the full goal
pose only in the final episode.

\begin{algorithm}[ht]
\caption{Hierarchical Subgoal Decomposition}
\label{alg:hierarchical}
\begin{algorithmic}[1]
\REQUIRE Start config $q_{\text{start}}$, Goal pose $(\mathbf{p}_{\text{goal}}, \theta_{\text{goal}})$,\\
\hspace{7.5mm} Obstacles $\mathcal{O}$, Visibility Graph $G_{\text{VG}}$
\ENSURE Valid action sequence $\pi_{\text{full}}$ or \textsc{Failure}

\textbf{Level 1: Waypoint Generation}

\STATE $\mathbf{p}_{\text{start}} \gets \mathbf{p}_N(q_{\text{start}})$
\STATE $V_{\text{path}} \gets \text{ShortestPath}(G_{\text{VG}}, \mathbf{p}_{\text{start}}, \mathbf{p}_{\text{goal}})$
\STATE $W \gets \text{MaximizeClearance}(V_{\text{path}}, \mathcal{O})$
\STATE $W \gets \text{Laplacian Smoothing}(W, \mathcal{O})$
\STATE Append $\mathbf{p}_{\text{goal}}$ to $W$ as terminal waypoint $\mathbf{w}_{m+1}$

\vspace{2mm}
\textbf{Level 2: Episodic Configuration Search}

\STATE $q_{\text{curr}} \gets q_{\text{start}}$
\STATE $\pi_{\text{full}} \gets \emptyset$

\FOR{$i = 1$ \textbf{to} $m+1$}
    \IF{$i = m+1$}
        \STATE $(\pi_{\text{ep}}, q_{\text{end}}) \gets \text{A*}(q_{\text{curr}}, \mathbf{w}_i, \theta_{\text{goal}})$
    \ELSE
        \STATE $(\pi_{\text{ep}}, q_{\text{end}}) \gets \text{A*}(q_{\text{curr}}, \mathbf{w}_i, \text{\textsc{Null}})$
    \ENDIF

    \IF{$(\pi_{\text{ep}}, q_{\text{end}}) = \textsc{Failure}$} \label{line:failcheck}
        \STATE \textbf{return} \textsc{Failure} \label{line:failreturn}
    \ENDIF

    \STATE $\pi_{\text{full}} \gets \pi_{\text{full}} \oplus \pi_{\text{ep}}$ \hfill
        \texttt{Append episode actions}
    \STATE $q_{\text{curr}} \gets q_{\text{end}}$ \hfill
\texttt{Start state for next episode}
\ENDFOR
\STATE \textbf{return} $\pi_{\text{full}}$
\end{algorithmic}
\end{algorithm}

\subsection{Adaptive Backtracking}

Committing to an intermediate waypoint constitutes a greedy decision. Consequently, if a planning episode times out, it implies that the preceding waypoint has possibly rendered the current spatial target unreachable. To mitigate this, we implement an additional optimization not described in Alg.~\ref{alg:hierarchical} (including these optimizations makes the pseudocode cumbersome).  If a search episode fails we do not terminate the search (as outlined in Lines~\ref{line:failcheck}--\ref{line:failreturn} for simplicity), we employ an adaptive backtracking mechanism: Upon episode segment timeout, the planner rolls back the search to the terminal configuration of a previously successful search episode, designated as the \emph{anchor}. The planner then uniformly redistributes the intervening spatial waypoints between the anchor's end-effector position and the subsequent target. Should any redistributed waypoint fall within an obstacle's interior, it is  projected outward along a ray originating from the obstacle's centroid. Finally, the search resumes from the anchor state utilizing this dynamically adjusted waypoint sequence.

\section{The Multi-Tier Collision-Detection Pipeline}
\label{sup:collision}

\begin{figure}[ht]
    \centering
    \includegraphics[width=0.75\linewidth]{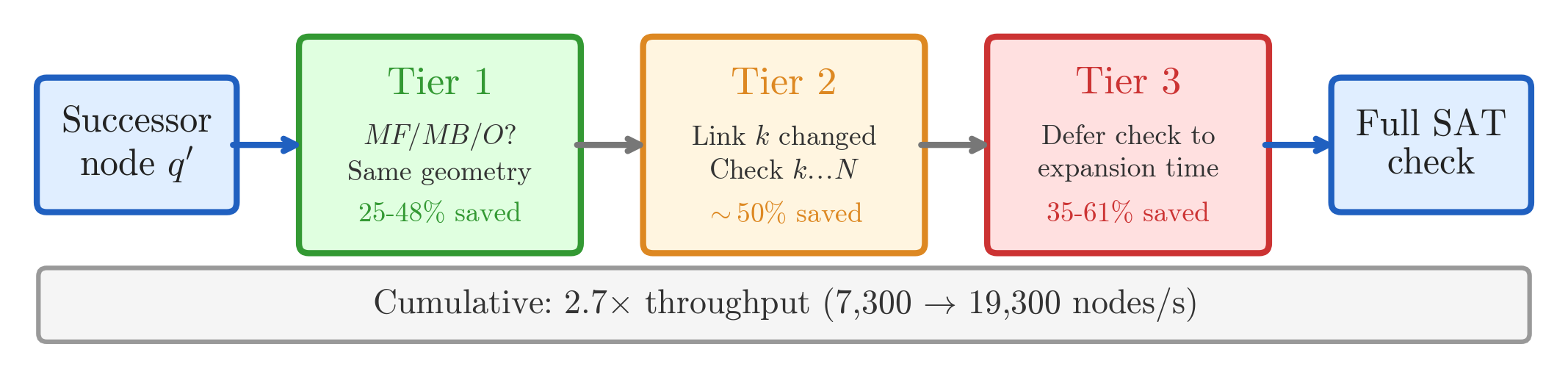}
    \caption{The multi-tier geometric validation pipeline. Tier~1 bypasses checks entirely for geometry-preserving actuator operations ($MF, MB, O$). Tier~2 limits intersection tests exclusively to the kinematic sub-chain downstream of a morphological change. Tier~3 defers execution via lazy evaluation. These cascading optimizations yield compounding computational savings.}
    \label{fig:collision_tiers}
\end{figure}

Fig.~\ref{fig:collision_tiers} illustrates the three-tiered collision-detection pipeline
introduced in Sec.~\ref{sec:multitier}. The three tiers address orthogonal sources of
redundancy, so their computational savings compound multiplicatively.

\section{Additional End-to-End Results}
\label{sup:fulltable}

Table~\ref{tab:experiments_full} reports 12 of the 44 tested scenarios; Table~\ref{tab:experiments}
reports a 6-scenario subset of these. The experimental
protocol is identical: the \emph{Baseline Planner} (A* using $h_{\text{euc}}$ and eager
validation) is compared against the \emph{Full Planner} (Lazy A* using $h_{\text{obs}}$,
multi-tier validation, and hierarchical decomposition), on an Intel Core i7 (16\,GB RAM)
with a 300-second timeout. ``TO'' denotes a timeout.

\begin{table}[ht]
\caption{End-to-end comparison between baseline planner and full planner across 12 representative scenarios of the 44 tested. Medians over 3 runs. For the Full Planner, node counts are summed over all search episodes (Appendix~\ref{sup:params_runs}).}
\label{tab:experiments_full}
\begin{center}
\begin{tabular}{@{}ll rr rr r@{}}
\toprule
& & \multicolumn{2}{c}{\textbf{Baseline}} & \multicolumn{2}{c}{\textbf{Full}} & \\
\cmidrule(lr){3-4} \cmidrule(lr){5-6}
\textbf{Scenario} & $w$ & \textbf{Nodes} & \textbf{Time} & \textbf{Nodes} & \textbf{Time} & \textbf{Speedup} \\
\midrule
$N=20$, 0 obs    & 1  & 59      & $<$1\,s  & 60      & $<$1\,s          & 1.0$\times$ \\
$N=35$, 1 obs    & 3  & 5{,}864 & 6.5\,s   & \textbf{29}  & $<$\textbf{1\,s} & 157$\times$ \\
$N=35$, 6 obs    & 3  & 4{,}967 & 4.6\,s   & 4{,}967 & \textbf{1.3\,s}  & 3.5$\times$ \\
$N=50$, 0 obs    & 3  & 450\,K  & 132\,s   & \textbf{146\,K} & \textbf{16\,s}   & 8.3$\times$ \\
$N=50$, 2 obs    & 3  & TO      & TO       & \textbf{73\,K}  & \textbf{16\,s} & $\infty$ \\
$N=50$, 6 obs    & 3  & 6{,}627 & 10.1\,s  & \textbf{786}    & $<$\textbf{1\,s} & 36$\times$ \\
$N=30$, wall     & 3  & 47\,K   & 44\,s    & \textbf{762}    & $<$\textbf{1\,s} & 174$\times$ \\
$N=30$, wall     & 1  & TO      & TO       & \textbf{1{,}315} & $<$\textbf{1\,s} & $\infty$ \\
$N=75$, 0 obs    & 10 & 473\,K  & 187\,s   & \textbf{282\,K}  & \textbf{39\,s}   & 4.8$\times$ \\
$N=75$, 3 obs    & 10 & 57\,K   & 146\,s   & \textbf{23\,K}   & \textbf{5.2\,s}  & 28$\times$ \\
$N=75$, 8 obs    & 10 & TO      & TO       & \textbf{154\,K} & \textbf{41\,s} & $\infty$ \\
$N=75$, 12 obs   & 10 & 18\,K   & 56\,s    & \textbf{12\,K}   & \textbf{3.4\,s}  & 17$\times$ \\
\bottomrule
\end{tabular}
\end{center}
\end{table}

\section{Additional Validations in Simulation: Randomized Environments and Sampling-based Motion Planning}
\label{sup:validations}

To ensure  evaluations do not overfit to hand-crafted topologies, we evaluated the pipeline on 45 procedurally generated environments with randomized obstacle layouts and goals. The planner successfully resolved 87\%, 73\%, and 47\% of the 20-, 40-, and 60-link instances, respectively. Failures predominantly occurred when goal poses were situated tightly against obstacle boundaries, where the MSR's macroscopic spatial footprint and limited tip-extension  constrain terminal maneuvering.

We also compared against a discrete Rapidly-exploring Random Tree (RRT) adapted for the MSR's action space. Empirically, RRT resolved only trivial, obstacle-free instances; on all constrained topologies, it routinely exhausted the 300\,s timeout or a 12\,GB memory limit. Furthermore, successful queries were orders of magnitude slower than our A* pipeline and yielded highly suboptimal paths, confirming that the MSR's discrete, temporally coupled state space is inherently hostile to undirected sampling.

\section{Hardware Validation and Kinematic Limitations}
\label{sup:hardware}

We validated synthesized trajectories on a physical 50-link MSR prototype (shown in Fig.~\ref{fig:robot_photo}). A short video of the prototype executing a planned trajectory between two barriers accompanies this paper (Appendix~\ref{sup:code}). In sparse environments with low ground friction, the idealized 2D kinematic model proved highly reliable, successfully propelling the hardware toward the target. However, the physical MSR is a compliant system governed by continuous material elasticity. In densely cluttered or high-friction regimes, external forces perturb the morphology, leading to localized divergence from the predicted footprint. Transitioning to complex or three-dimensional environments will  necessitate  dynamic modeling and closed-loop execution control.

\section{Experimental Protocol and Parameters}
\label{sup:params}

\subsection{Number of Runs}
\label{sup:params_runs}

Every entry in Tables~\ref{tab:challenge1} and~\ref{tab:challenge3}--\ref{tab:ablation} is the median of \textbf{3 independent runs}
of the same (configuration, scenario, weight) triple; the repetition count is set by
\texttt{REPETITIONS} in the experiment runner. Reported runtimes are wall-clock. The
released results comprise 660 such triples, i.e.\ 1{,}980 individual runs, recorded in
\texttt{results/raw\_results.csv} in the released code and data (Appendix~\ref{sup:code}) alongside the medians in
\texttt{results/summary.csv}.

Table~\ref{tab:challenge2} comes from a separate experiment, on a scenario that is not part of the 44-scenario suite, with the same planner settings. Its hierarchical entries are medians of 3 runs; each flat-search entry is a single run, with the memory cap lowered to 16{,}000\,MB. This experiment was run on a different machine (a laptop with an Intel Core~i7-1165G7), on which the planner runs roughly 4.5--5 times faster than on the workstation used for all other experiments. Its runtimes are therefore not comparable with those of the other tables.

With subgoal decomposition, the Full Planner runs one A* episode per subgoal. The node counts reported for it are sums over all episodes, including episodes that fail and are discarded by adaptive backtracking (Appendix~\ref{sup:alg}). The pre-computed \texttt{summary.csv} of the benchmark suite was produced by an earlier version of the experiment runner, which recorded only the last episode of each run. It therefore differs from the totals reported here in three Full Planner entries of Table~\ref{tab:experiments_full}: $N{=}35$ with 1 obstacle (28 recorded, 29 in total), and the 30-link wall at $w{=}3$ (24 recorded, 762 in total) and at $w{=}1$ (977 recorded, 1{,}315 in total). The released runner sums all episodes, and the documentation of the release lists these differences.

Because the planner is deterministic given a scenario file
(Appendix~\ref{sup:params_seed}), repetitions measure timing variability rather than
algorithmic variability. This is directly verifiable in the released data: solution cost
is identical across all three repetitions in \emph{every} one of the 660 triples, and for
the 373 triples in which all three runs completed within the resource limits, node
expansions are identical as well, leaving wall-clock runtime as the only quantity that
varies. Node expansions differ across repetitions only in the 287 triples where at least
one run exhausted the 300\,s timeout or the memory cap; there the count records how far
the search advanced before the limit was hit and therefore depends on machine load rather
than on the algorithm. The same holds within a hierarchical run when a single episode reaches the 15\,s episode timeout: in the $w{=}10$ row of Table~\ref{tab:challenge2}, the total node count ranged from 1.29M to 1.37M over the three runs, while the returned plan and its cost were identical.

\subsection{Final Parameter Values}

Table~\ref{tab:params} lists every parameter used in the reported experiments. All values
are those shipped in the released code and data, so the numbers below can be checked
directly against \texttt{Motion\_Planning\_Parameters.json}, the scenario files, and the
experiment runner.

\begin{table}[ht]
\caption{Parameter values used in all reported experiments.}
\label{tab:params}
\begin{center}
\begin{tabular}{@{}llr@{}}
\toprule
\textbf{Parameter} & \textbf{Symbol} & \textbf{Value} \\
\midrule
\multicolumn{3}{@{}l}{\emph{Search}} \\
A* weight (swept)                & $w$        & $\{1, 3, 10\}$ \\
Run timeout                      & --         & 300\,s \\
Memory cap                       & --         & 25\,000\,MB \\
Memory cap, flat runs of Table~\ref{tab:challenge2} & -- & 16\,000\,MB \\
Repetitions per configuration    & --         & 3 \\
\midrule
\multicolumn{3}{@{}l}{\emph{Goal tolerances}} \\
Position tolerance               & $\epsilon_p$      & 26 (28 in one scenario) \\
Orientation tolerance            & $\epsilon_\theta$ & 0.3\,rad \\
\midrule
\multicolumn{3}{@{}l}{\emph{Obstacle-aware heuristic}} \\
Obstacle buffer radius           & --         & $r_{\text{out}} + c$ \\
Workspace clearance              & $c$        & 1 \\
\midrule
\multicolumn{3}{@{}l}{\emph{Hierarchical decomposition}} \\
Laplacian smoothing strength     & $\alpha$   & 0.5 \\
Laplacian smoothing passes       & --         & 3 \\
Episode (segment) timeout        & --         & 15\,s \\
\midrule
\multicolumn{3}{@{}l}{\emph{Randomness}} \\
Planner random seed              & --         & 42 \\
Scenario-generation base seed    & --         & 2026 \\
\bottomrule
\end{tabular}
\end{center}
\end{table}

\subsection{Values Tried and Selection Criterion}

The A* weight $w$ is the only parameter swept in this work. Every scenario was run at all
three values $w \in \{1, 3, 10\}$, chosen to span optimal search ($w{=}1$), moderate
inflation ($w{=}3$), and aggressive inflation ($w{=}10$); all three are reported rather
than selected between, and the $w$ used for each reported row appears in the corresponding
table.

All remaining parameters in Table~\ref{tab:params} were held at their implementation
defaults and were \emph{not} tuned: no search was performed over $\alpha$, the number of
smoothing passes, the clearance, the goal tolerances, or the segment timeout, and no
reported result depends on having selected them. The goal tolerances are properties of
each benchmark scenario rather than planner settings. We note this explicitly so that the
reported gains are not mistaken for the product of parameter tuning; they follow from the
algorithmic interventions of Secs.~\ref{sec:challenge1}--\ref{sec:challenge3}.

\subsection{Determinism and Seeding}
\label{sup:params_seed}

Given a scenario file, the planner is deterministic: repeated runs expand the same nodes
and return the same trajectory, as long as no wall-clock limit is reached (Appendix~\ref{sup:params_runs}). Randomness enters in only two places, both seeded:

\begin{itemize}
\item \textbf{Randomized scenario generation} (Appendix~\ref{sup:validations}) uses a base
seed of 2026, incremented per scenario, so the 45 environments regenerate exactly.
\item \textbf{The RRT baseline} is seeded at 42.
\end{itemize}

The planner's own \texttt{random\_seed} field (default 42) is threaded through collision
detection, the planner building blocks, and the hierarchical planner, so any component
that consults it is reproducible.

\subsection{Computing Infrastructure}

All experiments except the one behind Table~\ref{tab:challenge2} (Appendix~\ref{sup:params_runs}) were run on an Intel Core~i7 workstation with 8~cores and 16\,GB of RAM.
Each planner run is single-threaded; the experiment runner executes up to 4~runs
concurrently, leaving headroom so that concurrency does not perturb the reported
wall-clock timings. The planner is built as \Cpp{}17 via the supplied
\texttt{compile\_cpp.sh} (CMake~3.10+, GCC~9+ or Clang~10+); the Python components,
including the RRT baseline and the experiment harness, require Python~3.8+ with
\texttt{shapely}, \texttt{matplotlib}, \texttt{numpy}, \texttt{heapdict},
\texttt{imageio}, and \texttt{pandas}.

\section{Code, Data and Media Availability}
\label{sup:code}

To facilitate further research on this platform and to serve as an educational resource,
we provide an open-source implementation of the planner in \Cpp{} (for computational
efficiency) and Python (GUI and visualization), together with the configurations and
scenario files used in all reported experiments. The complete source code, experiment
scripts and pre-computed results are available at \url{https://github.com/eyal-weiss/MSR_public};
see \texttt{START\_HERE.md} there for a build
and smoke test, and for a table mapping each reported claim to the script and result
file that produce it. The release includes a source snapshot of the Baseline Planner
(Sec.~\ref{sec:experiments}). The video of the hardware demonstration
(Appendix~\ref{sup:hardware}) is attached to the arXiv record of this paper as an
ancillary file.

\section{Extended Discussion of Future Work}
\label{sup:futurework}

Sec.~\ref{sec:conclusion} states the two extension directions in condensed form; we give the fuller
discussion here.

The most immediate extension of this framework is the generalization of the planning architecture to three-dimensional spatial environments. While the hierarchical subgoal decomposition and the structural collision-culling mechanisms (Tiers~1 and 2) extend trivially to $\mathbb{R}^3$, the geometric validation engine (Tier~3) will require transitioning from planar SAT evaluations to 3D convex distance algorithms, such as GJK~\citep{ericson2004realtime}. The key algorithmic challenge lies in formulating the obstacle-aware heuristic; as exact visibility graphs are computationally intractable in 3D, acquiring topological guidance will necessitate lightweight sampling-based approximations (e.g., PRM) or voxelized Dijkstra searches.

Furthermore, as established during our hardware validation, bridging the sim-to-real gap for highly articulated, compliant robots requires moving beyond idealized kinematic abstractions. Future iterations must integrate accurate non-linear dynamic models to account for continuous material elasticity. Coupling this enhanced physical modeling with closed-loop execution control will be essential to mitigate morphological drift under sustained gravitational and frictional loads during real-world deployment.

Beyond these, at least two further algorithmic directions remain. First, many distinct action sequences produce identical workspace configurations, introducing significant redundancy in the search space; techniques such as symmetry breaking, canonical forms, or beam search appear well suited to exploiting this redundancy and could yield non-trivial additional speedups. Second, more can be done to improve waypoint selection so as to avoid committing to unsolvable segments.

\end{document}